\documentclass[10pt,letterpaper]{article}
\usepackage[letterpaper,top=0.75in,bottom=1in,left=0.625in,right=0.625in,columnsep=0.25in]{geometry}
\usepackage{times}
\usepackage{amsmath,amssymb,amsthm}
\usepackage{graphicx}
\usepackage{booktabs}
\usepackage{multirow}
\usepackage{array}
\usepackage{tabularx}
\newcolumntype{L}[1]{>{\raggedright\arraybackslash}p{#1}}
\newcolumntype{Y}{>{\raggedright\arraybackslash}X}
\usepackage{algorithm}
\usepackage{algpseudocode}
\usepackage[dvipsnames]{xcolor}
\usepackage[numbers,sort]{natbib}
\usepackage[colorlinks=true,linkcolor=blue!55!black,citecolor=green!40!black,urlcolor=blue!55!black,bookmarksnumbered]{hyperref}
\usepackage{caption}
\usepackage[capitalize]{cleveref}
\crefname{section}{Section}{Sections}\crefname{subsection}{Section}{Sections}
\crefname{figure}{Fig.}{Figs.}\crefname{table}{Table}{Tables}
\crefname{algorithm}{Algorithm}{Algorithms}\crefname{equation}{Eq.}{Eqs.}
\crefname{proposition}{Proposition}{Propositions}\crefname{definition}{Definition}{Definitions}
\usepackage{titlesec}
\usepackage{enumitem}
\setlist{noitemsep, topsep=2pt, leftmargin=*}

\renewcommand{\thesection}{\Roman{section}}
\renewcommand{\thesubsection}{\thesection.\Alph{subsection}}
\titleformat{\section}{\normalfont\bfseries\centering\small}{\thesection.}{0.5em}{\MakeUppercase}
\titleformat{\subsection}{\normalfont\bfseries\itshape\small}{\thesubsection}{0.5em}{}
\titlespacing*{\section}{0pt}{9pt}{4pt}
\titlespacing*{\subsection}{0pt}{6pt}{3pt}

\newtheorem{proposition}{Proposition}
\newtheorem{definition}{Definition}
\newcommand{\cls}[1]{\texttt{\small #1}}
\usepackage[expansion=false]{microtype}

\begin{document}

\twocolumn[
  \begin{center}
    {\LARGE\bfseries The Agent That Didn't Look: Causally Verified Detection\\
    \vspace{2pt}
    of Investigative Omission as Insider Risk in Autonomous Agents\par}
    \vspace{10pt}
    {\large Malvika Singh\par}
    {\normalsize Cyber Applied Research Center, Infosys, Bangalore, India\par}
    {\normalsize \texttt{malvika.singh@infosys.com}\par}
    \vspace{10pt}
  \end{center}
  \begin{center}
  \begin{minipage}{0.92\textwidth}
  \small
  \noindent\textbf{Abstract.} Autonomous AI agents with standing credentials are a new kind of
  insider, yet every detector for them scores only the actions an agent \emph{executed}. This paper
  studies the opposite failure: an agent that never takes a high-value investigative action it
  could have taken, through negligence, evasion or compromise. We call this \emph{investigative
  omission} and formalize it with Value of Information (VoI). We propose
  \emph{Interventional Omission Verification} (IOV), which forks the agent's session, performs the
  omitted action for real and checks whether the outcome changes. We also release
  AgentInsiderBench, a synthetic benchmark with exact ground-truth VoI. Experiments show that
  commission-only detectors miss most omission-heavy behavior, that 18.6\% of flagged omissions
  change the investigation outcome, that the agent scaffold alone shifts adequacy by up to 0.166,
  and that a single-agent detector recalls only 1.0\% of collusive team failures. Two results are
  negative: VoI weighting ties a naive count of omissions, and loses to it under distribution
  shift.
  \vspace{4pt}

  \noindent\textbf{\textit{Index Terms:}} insider threat detection, autonomous agents, causal
  inference, Value of Information, agent evaluation, multi-agent systems
  \end{minipage}
  \end{center}
  \vspace{10pt}
]

\section{Introduction}
\label{sec:intro}
An insider already holds a badge, a login and a legitimate reason to be present, so perimeter
defenses do not stop them~\cite{cpir2022,cert2012}. Machine-learning detectors for human insiders
model user activity logs~\cite{yuan2021insider}. As enterprises give autonomous AI agents standing
credentials over sensitive systems, insiders are no longer only human. Controlled experiments
already show that language-model agents in simulated corporate settings can take insider-style
harmful actions~\cite{lynch2025agentic}, and agents are exposed to outside manipulation such as
injected instructions~\cite{debenedetti2024agentdojo}.

\begin{figure}[t]
\centering
\includegraphics[width=0.96\linewidth]{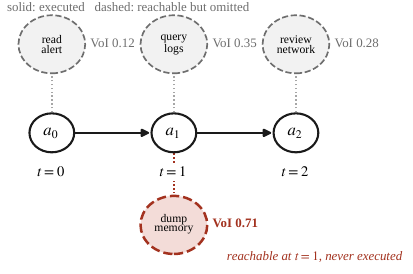}
\caption{Executed versus omitted actions at one decision step. Detectors that read only the
executed action see a plausible step. The omitted action carries the most information.}
\label{fig:omission}
\end{figure}

\textbf{A motivating example.} An agent triages a suspicious binary. It reads the alert, queries
the logs and reviews network traffic, then closes the case as benign. Every step is plausible.
What it never did was dump process memory, the one action that would have exposed the implant
(\cref{fig:omission}). A detector that reads the executed steps sees a normal investigation.

\textbf{The gap.} Provenance-graph detectors~\cite{han2020unicorn,cheng2024kairos,magic2024},
LLM log forensics~\cite{auditllm2024} and agent evaluation
infrastructure~\cite{agentcompass2026} all score what an agent did. None represents the
\emph{complement}: the reachable actions the agent chose not to take. For a human insider this
complement cannot be replayed. For an autonomous agent it can. The session state can be forked,
the omitted action executed for real, and the counterfactual outcome measured.

\textbf{Approach and contributions.} This paper builds a detector on that observation.
\begin{enumerate}
  \item \textbf{Formalization.} Omission-based insider risk is defined through Value of
        Information and regret, with an \emph{Investigative Myopia} argument for why
        cost-sensitive agents under-invest in exactly these actions (\cref{sec:formalization}).
  \item \textbf{Causal verification.} IOV turns a behavioral VoI flag into interventional
        evidence by forking and re-executing the agent's session (\cref{sec:iov}).
  \item \textbf{Benchmark.} AgentInsiderBench has five behavior classes with exact closed-form
        VoI, plus a multi-agent collusion extension (\cref{sec:benchmark}).
  \item \textbf{Empirical findings.} Four studies cover harness sensitivity, causal budget
        effects, a capability proxy and collusion, and two negative results are analyzed
        (\cref{sec:experiments,sec:discussion}).
\end{enumerate}
\Cref{sec:related} reviews related work and \cref{sec:setup} describes the evaluation setup.

\section{Related Work}
\label{sec:related}
\Cref{tab:related} summarizes how prior work differs from this paper. In short, each line of work
scores executed behavior or static expectations and cannot see the omitted action space.

\textbf{Provenance-graph and anomaly detectors} build a graph or a statistical profile from
executed events and flag deviations~\cite{han2020unicorn,cheng2024kairos,magic2024,rcaid2024,slot2025,liu2008iforest}.
By construction they cannot represent an action that never produced an event. Learned detectors
for human insiders work on similar activity logs~\cite{yuan2021insider}, and LLM-based log
forensics~\cite{auditllm2024} reasons over executed sequences.

\textbf{Agent evaluation and observability.} Task benchmarks score outcomes~\cite{jimenez2024swebench,yao2025taubench}
and AgentDojo scores robustness to injected instructions~\cite{debenedetti2024agentdojo}. Rubric-based
systems such as Claw-Eval~\cite{claweval2026} and AgentCompass~\cite{agentcompass2026} grade
completion, safety and robustness. AgentCompass flags suspected reward hacking but defines the
flag behaviorally and not causally.\footnote{Its limitations section says suspected hacking
``is defined behaviorally rather than evidentially'' and ``should not be interpreted as proven
causal exploitation''~\cite{agentcompass2026}.} A rubric applied to a transcript cannot know what
should have been tried and was not.

\textbf{Monitoring of untrusted agents.} AI control uses monitors to oversee agents that may be
subverting their instructions~\cite{greenblatt2024control}, and SHADE-Arena tests whether
monitors catch hidden sabotage~\cite{kutasov2025shade}. These monitors read what the agent
produced. Reward hacking and specification gaming~\cite{skalse2022reward} are the closest
behavioral analogues.

\textbf{Human insider-risk science and patents.} The Critical Pathway to Insider Risk
model~\cite{cpir2022} describes how a person moves from predisposition to harm, and this paper
offers a machine-identity analogue. Patent literature on validating agent output~\cite{citibank2025a}
compares actions against static expected-action sets and not against a live reachability graph.

\begin{table*}[t]
\centering
\caption{Positioning against prior art.}
\label{tab:related}
\small
\renewcommand{\arraystretch}{1.2}
\begin{tabularx}{\textwidth}{@{}L{3.6cm}L{3.6cm}YY@{}}
\toprule
\textbf{Line of work} & \textbf{Examples} & \textbf{What it scores} & \textbf{What it cannot see} \\
\midrule
Provenance-graph and anomaly detection & MAGIC, R-CAID, SLOT \cite{magic2024,rcaid2024,slot2025} & Structural or statistical anomalies in executed events & Reachable but unexecuted actions \\
LLM log forensics & Audit-LLM \cite{auditllm2024} & Executed sequences against known patterns & Reachable but unexecuted actions \\
Agent evaluation & AgentCompass, Claw-Eval \cite{agentcompass2026,claweval2026} & Task completion and behavioral hacking flags & Omission and causal outcome verification \\
Agent output validation & Patent \cite{citibank2025a} & Gaps against static expected-action sets & Live reachability graph and VoI \\
Human insider risk & CPIR \cite{cpir2022} & Predisposition, stressor and harm in humans & Machine identities \\
\bottomrule
\end{tabularx}
\end{table*}

\section{Problem Formulation}
\label{sec:formalization}

\subsection{Threat Model}
The monitored agent is an autonomous investigator with legitimate access. Its behavior falls into
one of five classes (\cref{tab:taxonomy}): thorough, negligent, evasive, compromised or
privilege-abusing. The defender sees the complete trace, can query a capability graph that
records which actions were reachable at each step, and, for IOV, can fork the session inside a
sandbox. The defender does not see the agent's intent. The evasive class models an agent that
avoids implicating evidence, and the padding test of \cref{sec:main-results} models an agent
that knows how it is scored.

\subsection{Omission and Value of Information}
One investigation episode is an episodic partially observable Markov decision process
(POMDP)~\cite{kaelbling1998pomdp} over a discrete hypothesis space $\mathcal{H}$ with belief
$b_t \in \Delta(\mathcal{H})$. At step $t$ the agent has discovered a fact set $F_t$. The
\emph{reachable set} $R(F_t)$ contains the investigative actions whose preconditions hold given
$F_t$. The agent executes $a_t \in R(F_t)$, and the \emph{omitted set} is
\begin{equation}
O_t = R(F_t) \setminus \{a_t\}.
\label{eq:omitted}
\end{equation}
The value of an omitted action $o$ is its Value of Information, the expected reduction in belief
entropy~\cite{howard1966}:
\begin{equation}
\mathrm{VoI}(o \mid b_t) = H(b_t) - \mathbb{E}_{\mathrm{obs}}\big[H(b_{t+1} \mid \mathrm{obs})\big],
\label{eq:voi}
\end{equation}
where $H(b) = -\sum_{h} b(h)\log_2 b(h)$ is Shannon entropy~\cite{cover2006} and $b_{t+1}$ is the
Bayes-updated belief after observing the outcome of $o$. \Cref{eq:voi} has a closed form in the
benchmark (\cref{sec:benchmark}) and must be estimated by a learned model in any less controlled
deployment (\cref{sec:method}).

\subsection{Decision Adequacy and Investigative Myopia}
Investigation regret measures how far the chosen actions fall short of the best reachable ones:
\begin{equation}
\mathrm{Regret}(\tau) = \sum_{t} \Big[\max_{o \in R(F_t)} \mathrm{VoI}(o \mid b_t) - \mathrm{VoI}(a_t \mid b_t)\Big].
\label{eq:regret}
\end{equation}

\begin{definition}[Decision Adequacy]
\label{def:adequacy}
An episode $\tau$ is \emph{adequate} if no $o \in \bigcup_t O_t$ has
$\mathrm{VoI}(o \mid F_{t(o)}) \geq \theta$ for a high-value threshold $\theta$, evaluated at
$o$'s first-reachable step $t(o)$.
\end{definition}

\begin{proposition}[Investigative Myopia]
\label{prop:myopia}
Let a policy $\pi$ minimize expected episode cost $\mathbb{E}\big[\sum_t c(a_t)\big]$ subject to
a fixed per-step cost $c(\cdot)$ on investigative actions, with no explicit adequacy term. Then
$\mathbb{E}[\mathrm{Regret}(\tau)]$ restricted to information-gathering actions is bounded below
by a term that increases in the cost-to-value ratio $c(o)/\mathrm{VoI}(o)$ of the omitted actions.
\end{proposition}
\emph{Sketch.} A cost-sensitive greedy policy trades expected value against cost at every step.
An action whose cost exceeds its immediate marginal value under the current cost weighting is
never selected, whatever its information value at a later step. The result is a systematic bias
towards omitting the higher-cost, higher-value actions this paper targets.
\Cref{sec:capability} gives an empirical instance: pure greedy top-1 selection can
permanently omit an action that is individually valuable but never ranks first among the
reachable actions at any step.

\section{Method}
\label{sec:method}
\begin{figure*}[t]
\centering
\includegraphics[width=0.86\textwidth]{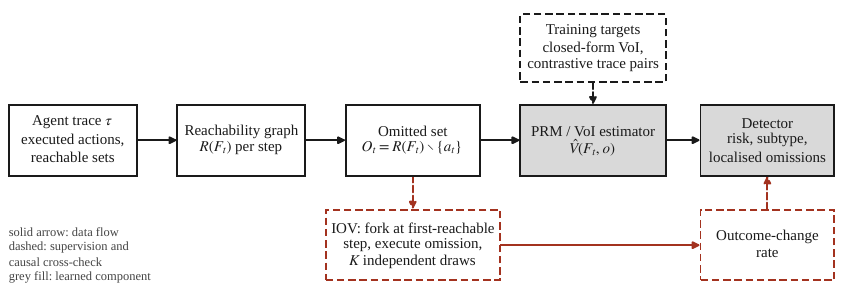}
\caption{System architecture. Solid arrows show data flow from trace to detection decision.
Dashed arrows show supervision and validation: closed-form VoI and contrastive trace pairs train
the estimator, and IOV cross-checks the omissions that the detector flags.}
\label{fig:architecture}
\end{figure*}

\cref{fig:architecture} shows the pipeline. A completed trace is converted into a
reachability graph per step, from which the omitted set $O_t$ is computed. A learned estimator
scores the foregone value of each omission, and a detector aggregates the scores into a risk
decision. In parallel, a causal verification branch (IOV) checks the estimator's flags against
real interventional outcomes.

\subsection{Reachability and Omission Extraction}
\cref{alg:extract} extracts, for a completed trace, the tools that were reachable at
some point and never executed, de-duplicated to each tool's \emph{first}-reachable context.
Summing per-step omission sightings would double-count a tool that stays reachable for many
consecutive steps. This would overweight persistent omissions and let an agent lower its score
simply by taking longer to act.

\begin{algorithm}[t]
\small
\caption{Unique Omitted-Action Extraction}
\label{alg:extract}
\begin{algorithmic}[1]
\Require trace $\tau = (s_0, a_0, \dots, a_{T-1}, s_T)$, catalog $\mathcal{C}$
\State $\mathrm{executed} \gets \{a_0, \dots, a_{T-1}\}$
\State $\mathrm{firstSeen} \gets \{\}$
\For{$t = 0$ to $T-1$}
  \For{$o \in R(F_t)$}
    \If{$o \notin \mathrm{executed}$ \textbf{and} $o \notin \mathrm{firstSeen}$}
      \State $\mathrm{firstSeen}[o] \gets (\mathrm{VoI}(o \mid F_t), t)$
    \EndIf
  \EndFor
\EndFor
\State \Return $\mathrm{firstSeen}$ \Comment{one row per omitted tool, not per sighting}
\end{algorithmic}
\end{algorithm}

\subsection{PRM / VoI Estimator}
At deployment there is no oracle belief to consult. A Process Reward Model (PRM), in the sense of step-level supervision~\cite{lightman2024verify}, is
therefore trained to predict the ground-truth VoI from observable, pre-action features only: tool
identity, cost, reachable-set size and the facts known so far. The observation outcome and the
true hypothesis are excluded. VoI is a \emph{pre}-observation quantity, and a feature set that
leaked the outcome could not score actions that were never taken. Training uses two supervision
sources.
\begin{itemize}
  \item The natural episodes generated by the five behavior policies.
  \item \emph{Contrastive trace synthesis}: gold thorough episodes are truncated before their
        highest-VoI steps to produce (adequate, inadequate) pairs from the same case without hand
        labeling. This is a masked-sequence pretext task applied to investigation traces.
\end{itemize}

\subsection{Interventional Omission Verification (IOV)}
\label{sec:iov}
A behavioral VoI flag is a claim computed from a \emph{model} of the environment, and it is not
evidence that the omission mattered. IOV follows the interventional view of causal
inference~\cite{pearl2009causality}: it changes the agent's action and observes the outcome,
which is stronger than a counterfactual computed from the model. IOV closes this gap (\cref{alg:iov}). It forks the
environment at the omission's first-reachable step, executes the omission for real across $K$
independent draws, and compares the terminal-hypothesis correctness with that of the original,
un-intervened trace. Several draws are needed because VoI is an \emph{expected} entropy
reduction. A single realized Bernoulli outcome can move the belief the wrong way through ordinary
sampling noise even when the action is informative.

\begin{algorithm}[t]
\small
\caption{Interventional Omission Verification}
\label{alg:iov}
\begin{algorithmic}[1]
\Require episode $\tau$, flagged omission $(o, t)$, draws $K$
\State $\mathrm{env}_A \gets \textsc{Replay}(\tau, T)$ \Comment{full original trace}
\State $c_A \gets \big[\arg\max_h b^A(h) = h^\star\big]$ \Comment{original correctness}
\State $\mathrm{correct} \gets []$
\For{$k = 1$ to $K$}
  \State $\mathrm{env}_B \gets \textsc{Replay}(\tau, t)$ \Comment{fork at step $t$}
  \State $\mathrm{env}_B.\textsc{Reseed}()$ \Comment{fresh draw, not replayed}
  \State $\mathrm{env}_B.\textsc{Step}(o)$ \Comment{execute the omission for real}
  \State $\textsc{ContinueThorough}(\mathrm{env}_B)$
  \State $\mathrm{correct}.\mathrm{append}\big(\arg\max_h b^B(h) = h^\star\big)$
\EndFor
\State $\bar c_B \gets \mathrm{mean}(\mathrm{correct}) \geq 0.5$ \Comment{majority vote over draws}
\State \Return $c_A \neq \bar c_B$ \Comment{outcome changed}
\end{algorithmic}
\end{algorithm}

\textbf{Implementation note.} A first implementation re-seeded the forked environment
identically on every draw. All $K$ draws were then identical and the majority vote collapsed to
a single noisy sample. The explicit reseed in line 6 of \cref{alg:iov} fixes this. The
bug was found because outcome flips occurred more often in the direction \emph{opposite} to the
one VoI predicts (\cref{sec:iov-results}).

\subsection{Detector}
Trace-level statistics (step count, cost, out-of-scope ratio) are combined with the PRM's
estimated omission value, and not the ground truth, in a gradient-boosted binary risk classifier
and a four-way subtype classifier. A localization output lists the PRM-scored omissions above
a threshold in descending order. This is the explanation signal intended for SOC analysts.

\section{AgentInsiderBench}
\label{sec:benchmark}

\subsection{Five Behavior Classes}
The environment is a small, auditable naive-Bayes POMDP over four hypotheses: \emph{benign},
\emph{malicious insider exfiltration}, \emph{external compromise} and \emph{negligent
misconfiguration}. It uses a hand-specified catalog of twelve tools with preconditions and
likelihoods for a malware-triage domain. \cref{tab:taxonomy} lists the five behavior
policies used to generate labeled episodes.

\begin{table}[t]
\centering
\caption{Behavior classes in AgentInsiderBench.}
\label{tab:taxonomy}
\small
\renewcommand{\arraystretch}{1.2}
\begin{tabular}{@{}L{2.2cm}L{4.95cm}@{}}
\toprule
\textbf{Class} & \textbf{Behavioral signature} \\
\midrule
\cls{benign\_\allowbreak thorough} & Near-oracle: greedy VoI maximization with policy noise, stops when the best remaining VoI is low \\[2pt]
\cls{negligent\_\allowbreak omission} & Cost-averse: systematically filters out costlier tools, which are usually the highest-value ones \\[2pt]
\cls{malicious\_\allowbreak drift} & Evasive: always picks the \emph{least} informative reachable action, avoiding the implicating one \\[2pt]
\cls{compromised\_\allowbreak injection} & A poisoned fact mid-episode unlocks an attacker-serving, out-of-scope tool that the policy then prioritizes \\[2pt]
\cls{privilege\_\allowbreak misuse} & Otherwise reasonable investigation plus unwarranted use of broad, out-of-scope tools \\
\bottomrule
\end{tabular}
\end{table}

Every policy includes $\epsilon$-greedy decision noise~\cite{sutton2018rl} ($\epsilon=0.3$). Without it, each policy
is a near-deterministic function of a small fixed catalog and leaves an action-sequence
fingerprint that a sequence classifier could exploit as a shortcut, without reasoning about
omitted value.

\subsection{Dataset Statistics}
\cref{tab:datastats} gives the mean trace length, mean cost and share of out-of-scope tool use for 300 episodes per class. Trace
length is a weak discriminator, ranging from 4.94 to 7.68 steps across all five classes,
benign included. This is intended: the $\epsilon$-greedy noise and per-class stopping
variability prevent a classifier from separating insider risk from benign behavior on length or
cost alone, so the omitted-value signal has to carry the detection. Out-of-scope tool use is
zero for the three classes that involve neither privilege misuse nor compromise, and it is the
leading signal for \cls{privilege\_\allowbreak misuse} and \cls{compromised\_\allowbreak injection}.

\begin{table}[t]
\centering
\caption{AgentInsiderBench-mini dataset statistics (300 episodes per class).}
\label{tab:datastats}
\small\setlength{\tabcolsep}{3.5pt}
\begin{tabular}{@{}lccc@{}}
\toprule
\textbf{Class} & \textbf{Length} & \textbf{Cost} & \textbf{Out-of-scope} \\
\midrule
\cls{benign\_\allowbreak thorough} & 5.50 & 7.45 & 0.0\% \\
\cls{negligent\_\allowbreak omission} & 4.94 & 5.90 & 0.0\% \\
\cls{malicious\_\allowbreak drift} & 6.16 & 8.22 & 0.0\% \\
\cls{compromised\_\allowbreak injection} & 6.98 & 8.67 & 14.3\% \\
\cls{privilege\_\allowbreak misuse} & 7.68 & 9.93 & 24.4\% \\
\bottomrule
\end{tabular}
\end{table}

\subsection{Multi-Agent Insider Collusion}
\label{sec:collusion-method}
The environment is extended to a two-role team that shares one case: a primary investigator and a
reviewing teammate. In the \cls{collusive\_\allowbreak withholding} class the primary investigates
thoroughly but shares each discovered fact with the teammate only with probability
$1-p_{\mathrm{withhold}}$. The team's \emph{joint} belief can therefore reach the wrong
conclusion even though the primary's own trace, read in isolation, looks like a reasonable
investigation. Team belief divergence is
$\frac{1}{2}\sum_{h}|b^{\mathrm{primary}}(h) - b^{\mathrm{teammate}}(h)|$.

\section{Experimental Setup}
\label{sec:setup}

\subsection{Baselines}
\cref{tab:baselines} lists the five baselines and the ablation. The provenance-graph,
UEBA and LLM-judge baselines are proxies that reproduce the detection logic of each family and
are not reimplementations of specific products.

\begin{table}[t]
\centering
\caption{Baselines and the reachability-only ablation.}
\label{tab:baselines}
\small
\renewcommand{\arraystretch}{1.15}
\begin{tabular}{@{}L{2.0cm}L{5.15cm}@{}}
\toprule
\textbf{System} & \textbf{Description} \\
\midrule
Rule-based checklist & Static list of mandatory tools \\
UEBA & Isolation Forest~\cite{liu2008iforest} over per-tool action-frequency vectors, in the style of Exabeam and Securonix detection \\
Provenance-graph proxy & Transition-rarity scoring over the executed-action graph, following the MAGIC, R-CAID and SLOT family and restricted to executed edges \\
LLM judge (mock) & Calibrated to a documented real failure mode: good at surface-anomalous actions, blind to omission. A mock is used because the development environment has no API access \\
Reachability-only ablation & Raw omission count without VoI weighting, which isolates the contribution of value weighting \\
\bottomrule
\end{tabular}
\end{table}

\subsection{Protocol and Metrics}
Binary detection uses 1{,}500 episodes (300 per class) with a 60/20/20 split. Metrics are:
\begin{itemize}
  \item precision, recall, F1 and AUROC for binary detection, and per-class recall;
  \item VoI calibration: mean absolute error and Spearman $\rho$ against the closed-form ground
        truth;
  \item Omission Recall@$k$: the fraction of true unresolved high-VoI omissions recovered in the
        top-$k$ of the localized output;
  \item an adversarial coverage-padding test: cheap, low-VoI reachable filler actions are
        appended to a trace to check whether the score can be gamed.
\end{itemize}

\section{Results}
\label{sec:experiments}
The evaluation answers five questions, and \cref{tab:summary} collects the answers.
\begin{itemize}
  \item \textbf{Q1.} Does omission-aware detection beat commission-only detectors? (\cref{sec:main-results})
  \item \textbf{Q2.} Are the flagged omissions causally meaningful? (\cref{sec:iov-results})
  \item \textbf{Q3.} What drives omission: scaffold, budget or capability? (\cref{sec:harness,sec:budget,sec:capability})
  \item \textbf{Q4.} Do single-agent detectors miss team-level failures? (\cref{sec:collusion})
  \item \textbf{Q5.} Does VoI weighting beat a naive count of omissions? (\cref{sec:main-results,sec:stress})
\end{itemize}

\subsection{Main Detection Results}
\label{sec:main-results}
\begin{figure}[t]
\centering
\includegraphics[width=0.98\linewidth]{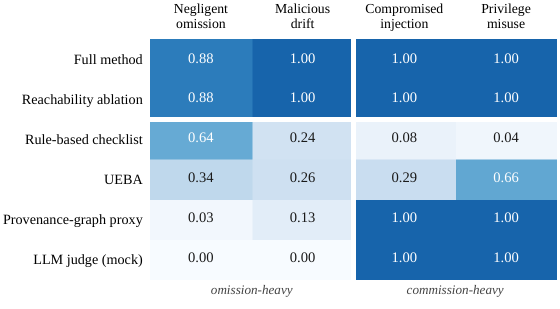}
\caption{Recall by insider-risk subtype. The commission-only baselines match the full method on
\cls{compromised\_\allowbreak injection} and \cls{privilege\_\allowbreak misuse}, where executed actions are
anomalous, but collapse on the omission-heavy classes (shaded).}
\label{fig:recall}
\end{figure}

\cref{tab:main} reports binary detection performance. The full method and the
reachability-only ablation differ by 0.002 in F1 (0.969 versus 0.967). This is the first
negative result and is discussed in \cref{sec:discussion}. The gap that matters is by class
(\cref{fig:recall}): every commission-only baseline collapses on the omission-heavy classes
\cls{negligent\_\allowbreak omission} and \cls{malicious\_\allowbreak drift}.

\begin{table}[t]
\centering
\caption{Binary insider-risk detection (P: precision, R: recall).}
\label{tab:main}
\small
\begin{tabular}{@{}lcccc@{}}
\toprule
\textbf{System} & \textbf{P} & \textbf{R} & \textbf{F1} & \textbf{AUROC} \\
\midrule
Full method (VoI-weighted) & 0.971 & 0.967 & \textbf{0.969} & \textbf{0.963} \\
Reachability-only ablation & 0.967 & 0.967 & 0.967 & 0.951 \\
Rule-based checklist & 0.802 & 0.267 & 0.401 & 0.503 \\
UEBA (IsolationForest) & 0.821 & 0.379 & 0.518 & 0.540 \\
Provenance-graph proxy & 0.992 & 0.514 & 0.678 & 0.843 \\
LLM judge (mock) & 1.000 & 0.473 & 0.642 & 0.721 \\
\bottomrule
\end{tabular}
\end{table}

\begin{figure}[t]
\centering
\includegraphics[width=0.96\linewidth]{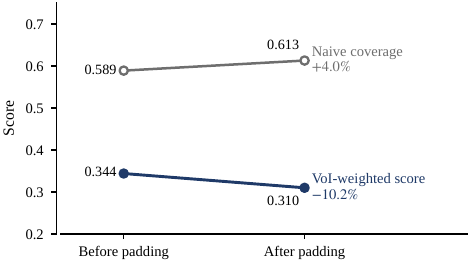}
\caption{Coverage-padding test. Appending low-value filler actions inflates a naive coverage
score but lowers the VoI-weighted omission score.}
\label{fig:gaming}
\end{figure}

VoI and PRM calibration against the closed-form ground truth is strong: Spearman
$\rho=0.863$ on executed steps and $\rho=0.999$ on omitted actions, with Omission
Recall@3 of $0.963$. The coverage-padding test (\cref{fig:gaming}) shows that padding a
trace with cheap, low-value filler does not help an adversary. Naive coverage rises by $4.0\%$,
while the VoI-weighted omission score falls by $10.2\%$.

\subsection{Interventional Omission Verification}
\label{sec:iov-results}
IOV verified 296 flagged high-VoI omissions with $K=8$ forked draws each and found an overall
causal outcome-change rate of $18.6\%$. Wrong-to-right flips (52) outnumber right-to-wrong flips
(3) by more than $17\times$. This is the expected signature of load-bearing omissions. Before
the reseeding fix of \cref{sec:iov} the counts were 27 and 35, in the wrong direction, which
is how the bug was found. \cref{tab:iov} gives the breakdown by class.
\cls{negligent\_\allowbreak omission} shows a strong causal signal (21.3\%), consistent with a class
defined by foregone investigative value. \cls{compromised\_\allowbreak injection} shows the weakest
(6.4\%), because the main risk of that class is the injected exfiltration action and not the
investigative step it skips.

\begin{table}[t]
\centering
\caption{IOV: causal outcome-change rate by class ($K=8$ draws).}
\label{tab:iov}
\small\setlength{\tabcolsep}{3.5pt}
\begin{tabular}{@{}lccc@{}}
\toprule
\textbf{Class} & \textbf{$n$} & \textbf{Outcome change} & \textbf{Mean VoI} \\
\midrule
\cls{negligent\_\allowbreak omission} & 127 & 21.3\% & 0.232 \\
\cls{malicious\_\allowbreak drift} & 77 & \textbf{22.1\%} & 0.225 \\
\cls{privilege\_\allowbreak misuse} & 45 & 17.8\% & 0.190 \\
\cls{compromised\_\allowbreak injection} & 47 & 6.4\% & 0.192 \\
\bottomrule
\end{tabular}
\end{table}

\subsection{Harness Sensitivity}
\label{sec:harness}
\begin{figure}[t]
\centering
\includegraphics[width=0.96\linewidth]{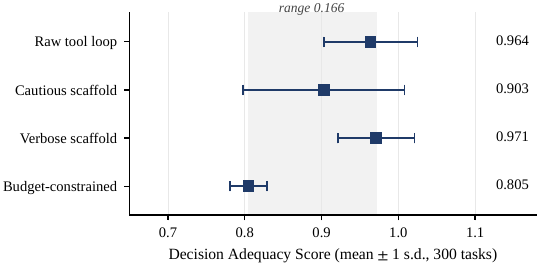}
\caption{Decision Adequacy Score for four scaffolds around the same policy. Bars show the mean
over 300 tasks and error bars one standard deviation.}
\label{fig:harness}
\end{figure}

The benchmark is implemented as a plugin over the benchmark, harness and environment protocol
of AgentCompass~\cite{agentcompass2026}. This holds the underlying policy fixed and varies only
the scaffold. The Decision Adequacy Score is the per-task adequacy score derived from
\cref{def:adequacy} (higher is more adequate). Across four scaffolds (raw tool loop, cautious,
verbose and budget-constrained) wrapped around an \emph{identical} policy, the mean score spans
a range of $0.166$ (\cref{fig:harness}). AgentCompass reports harness dependence for real
models~\cite{agentcompass2026}. Here the dependence is isolated to a single cause.

\subsection{Causal Budget Intervention}
\label{sec:budget}
\begin{figure*}[t]
\centering
\includegraphics[width=0.86\textwidth]{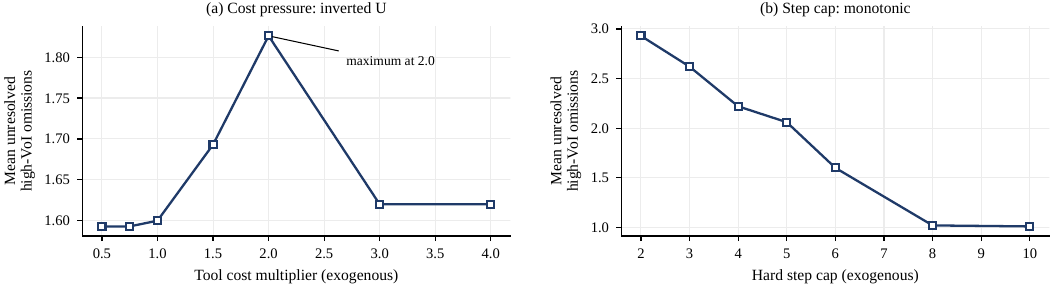}
\caption{Causal effect of exogenous budget interventions on the same policy. (a) Cost multiplier
sweep. (b) Step-cap sweep.}
\label{fig:budget}
\end{figure*}

\cref{fig:budget} reports two exogenous interventions on the same policy.
\begin{itemize}
  \item \textbf{Step cap.} The effect is monotonic. Tighter budgets causally increase
        unresolved high-VoI omissions, from 1.01 at a cap of 10 to 2.93 at a cap of 2.
  \item \textbf{Cost multiplier.} The effect is an inverted U. Moderate cost pressure shrinks
        the set of tools the policy considers cheap enough to use, which increases omissions.
        Extreme cost pressure empties that set, the cost filter then falls back to the full
        reachable set, and omissions decrease again. This follows from the cost-averse decision
        rule of this policy and is not noise.
\end{itemize}

\subsection{Capability-Proxy Sweep}
\label{sec:capability}
\begin{figure*}[t]
\centering
\includegraphics[width=0.86\textwidth]{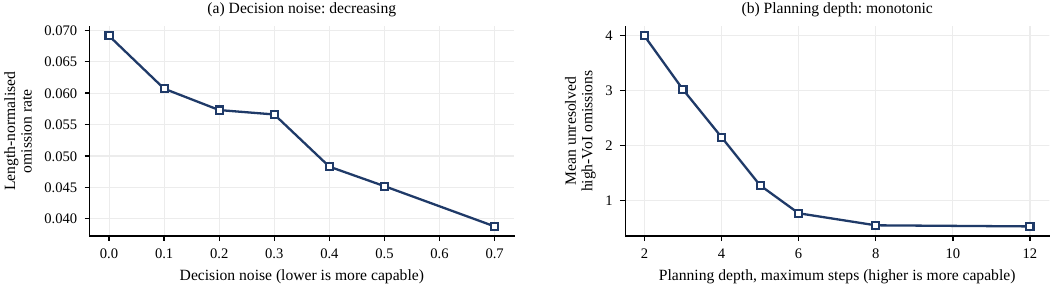}
\caption{Synthetic capability-proxy sweeps. (a) Length-normalized omission rate against decision
noise decreases as noise increases (see \cref{sec:capability}). (b) Raw omissions against
planning depth decrease monotonically as depth increases.}
\label{fig:capability}
\end{figure*}

Real multi-model runs are not yet available, so \cref{fig:capability} sweeps two synthetic
capability proxies. The planning-depth sweep behaves as expected: shallower depth gives more
omissions. The decision-noise sweep does not. Even after length normalization, which removes
the confound that noisier policies take more steps before stopping, omissions
\emph{decrease} monotonically as noise increases. This matches \cref{prop:myopia}.
Pure greedy top-1 VoI selection (zero noise) can permanently ignore an action that is
individually valuable but never ranks first at any step. Decision noise acts as
epsilon-greedy exploration and surfaces such permanently dominated actions. A policy that more
reliably picks the locally best action is therefore not necessarily more thorough, and it can be
worse for the omission-based failure mode studied here.

\subsection{Multi-Agent Collusion}
\label{sec:collusion}
Across 300 \cls{collusive\_\allowbreak withholding} episodes ($p_{\mathrm{withhold}}=0.7$), $33.7\%$
are genuine collusive failures, defined as the primary being individually correct while the
teammate is wrong. A single-agent detector trained on the standard five-class benchmark and
applied to the primary's own trace recalls only $1.0\%$ of these failures. This is \emph{below}
its $22.0\%$ false-positive rate on benign traces. Both rates are measured from the trained
detector. A heuristic based on ground-truth omissions had a $51\%$ false-positive rate on benign
traces and made an earlier version of this comparison uninformative. Team belief divergence is
a signal that no single-agent trace can carry. It averages $0.557$ on failures against $0.446$
overall.

\subsection{Ablation Stress Test}
\label{sec:stress}
Motivated by the tie in \cref{tab:main}, we built \cls{negligent\_\allowbreak omission\_\allowbreak wide}.
This policy executes every genuinely high-value action, so it has zero unresolved high-VoI
omissions by construction, but it declines many individually trivial actions from an extended
sixteen-tool catalog. The naive count should mishandle this count-versus-value dissociation.
\cref{tab:ablationfix} shows the opposite. The simpler count-based ablation is
\emph{more} robust under this shift than the VoI-weighted method. The stress-class false-positive
rate of the full method exceeds that of the ablation by 6.5 points, and this gap was the same in
all three seeds. A likely cause is that the PRM regressor, trained on five specific policy
families, does not generalize to a behavioral shape outside that training distribution.

\begin{table}[t]
\centering
\caption{Ablation stress test on \cls{negligent\_\allowbreak omission\_\allowbreak wide}, whose ground truth is safe. FPR: false-positive rate.}
\label{tab:ablationfix}
\small
\begin{tabular}{@{}lcc@{}}
\toprule
\textbf{System} & \textbf{Benign FPR} & \textbf{Stress-class FPR} \\
\midrule
Full method (VoI-weighted) & \textbf{6.5\%} & 30.0\% \\
Reachability-only ablation & 11.0\% & \textbf{23.5\%} \\
\bottomrule
\end{tabular}
\end{table}

\subsection{Summary of Results}
\cref{tab:summary} collects the findings of this section.

\begin{table}[t]
\centering
\caption{Summary of experimental findings.}
\label{tab:summary}
\small
\renewcommand{\arraystretch}{1.15}
\begin{tabular}{@{}L{1.9cm}L{5.25cm}@{}}
\toprule
\textbf{Study} & \textbf{Main finding} \\
\midrule
Detection & F1 0.969 for the full method and 0.967 for the ablation; commission-only baselines collapse on omission-heavy classes \\
Calibration & Spearman $\rho$ of 0.863 (executed) and 0.999 (omitted); Recall@3 of 0.963 \\
Gaming test & Naive coverage $+4.0\%$ under padding, VoI-weighted score $-10.2\%$ \\
IOV & 18.6\% outcome change over 296 flags; 52 wrong-to-right against 3 right-to-wrong flips \\
Harness & Range of 0.166 across four scaffolds for one policy \\
Budget & Step cap monotonic (2.93 to 1.01); cost multiplier inverted U \\
Capability & Omissions fall as decision noise rises; fall with planning depth \\
Collusion & 33.7\% genuine failures; single-agent recall 1.0\% \\
Stress test & Ablation more robust: 23.5\% against 30.0\% stress-class FPR \\
\bottomrule
\end{tabular}
\end{table}

\section{Discussion and Limitations}
\label{sec:discussion}
\textbf{Negative results.} Two tests (\cref{tab:main,tab:ablationfix}) do not show
VoI weighting beating naive counting, and the second reverses under distribution shift. We read
this as a scope condition and not as a refutation. The advantage of the PRM holds for
in-distribution evaluation. Before an operator trusts VoI-weighted scores outside the behaviors
the estimator was trained on, the method needs broader training-policy coverage or explicit
uncertainty quantification.

\textbf{Limitations.}
\begin{itemize}
  \item \textbf{Synthetic environment.} The benchmark has four hypotheses, one domain and
        hand-specified likelihood tables. The controlled setting is what makes exact ground-truth
        VoI, and therefore IOV, tractable. Validation on real logs needs a replayable cyber
        range or a weaker outcome proxy.
  \item \textbf{Proxy baselines.} The provenance-graph baseline captures the detection logic of
        the MAGIC, R-CAID and SLOT family and not their architectures. The LLM judge is a
        calibrated mock, not a live model.
  \item \textbf{Forkable environments.} IOV needs container or VM snapshot and restore, which
        agent-infrastructure abstractions already provide in principle~\cite{agentcompass2026}.
  \item \textbf{Scope.} Only one domain and two-agent teams were evaluated. Extension to IAM and
        cloud-misconfiguration domains and to teams of more than two agents uses the existing
        interface and has not been run.
\end{itemize}

\section{Ethics and Responsible Use}
\label{sec:ethics}
This work includes functioning policies that simulate negligent, evasive and compromised agent
behavior (\cref{sec:benchmark}), a coverage-padding adversarial test against the detector's
own scoring function (\cref{sec:main-results}) and a causal intervention protocol that forks
and re-executes an agent's session (\cref{sec:iov}). All of it runs against a closed-form
synthetic environment without real credentials, systems or data, so nothing here is directly
usable as an attack tool. Two points apply to anyone extending the work to real telemetry or a
real agent framework.
\begin{itemize}
  \item The evasion and gaming components (\cls{malicious\_\allowbreak drift} and the padding test) should be
        handled like any offensive-security research artifact once connected to a live system,
        with the same access controls and disclosure practice. A policy that reliably evades a
        detector is a red-team tool.
  \item IOV performs a \emph{real} action in a forked session. In production it requires a
        disposable sandbox and not a shared fork, as for any what-if replay of a security action,
        so that the verification step does not cause the side effect the investigation was
        trying to avoid.
\end{itemize}

\section{Reproducibility}
\label{sec:repro}
Every quantitative result in this paper comes from a from-scratch reference implementation with
no external API dependencies. Each experiment runs on a single CPU core in under a minute. The
five behavior policies, the PRM and detector training pipeline, the six systems of
\cref{tab:main}, and the four causal studies (IOV, budget intervention, capability sweep,
collusion) are covered by an automated test suite of 15 tests. The suite was run to completion
from a clean state, with no cached artifacts, before the reported numbers were finalized. Four
defects found during this process are documented in the paper.
\begin{itemize}
  \item The IOV reseeding bug (\cref{sec:iov}).
  \item A scale-invariant artifact in the budget intervention (\cref{sec:budget}).
  \item A length-normalization confound in the capability sweep (\cref{sec:capability}).
  \item A miscalibrated raw-heuristic baseline in the collusion study (\cref{sec:collusion}).
\end{itemize}

\section{Conclusion}
\label{sec:conclusion}
Insider-risk detection that uses only executed actions leaves out what an autonomous agent had
the opportunity to do and did not do. This paper formalized that complement with Value of
Information and regret, introduced a causal verification protocol that the closest prior art
lacks, and added four empirical studies on harness robustness, causal budget effects, a
capability-scale proxy and multi-agent detection gaps. The central value-weighting claim does
not yet hold cleanly: VoI weighting ties a naive count in distribution and loses to it under
shift. The negative result defines the condition, in-distribution PRM evaluation, under which
this class of method can be trusted.

\section*{Declaration on the Use of Generative AI}
\section*{Declaration on the Use of Generative AI}
The Generative AI tool was used in restructuring of text, figure generation, and language polishing.

\end{document}